\documentclass[10pt,twocolumn,letterpaper]{article}

\usepackage{cvpr}              

\usepackage{cuted}
\usepackage{cuted}

\definecolor{cvprblue}{rgb}{0.21,0.49,0.74}
\usepackage[pagebackref,breaklinks,colorlinks,allcolors=cvprblue]{hyperref}
\usepackage{tabularx}
\usepackage{array}

\def\confName{CVPR}
\def\confYear{2027}

\title{Anticipating When and Where Gaze Will Shift}

\author{
Dinithi Dissanayake$^{1}$ \quad
Jaliya Kodithuwakku$^{1}$ \quad
Chitralekha Gupta$^{2}$ \\[3pt]
Sanjay Saha$^{1}$ \quad
Suranga Nanayakkara$^{1}$ \\[6pt]
$^{1}$National University of Singapore, Singapore\\
$^{2}$Massachusetts Institute of Technology, Cambridge, MA, USA\\[4pt]
{\small\texttt{dinithid@u.nus.edu, jaliya@ahlab.org, chitra\_g@mit.edu}}\\
{\small\texttt{\{sanjay.saha,scn\}@nus.edu.sg}}
}
\begin{document}

\twocolumn[{
\renewcommand\twocolumn[1][]{#1}
\maketitle
\begin{center}
    \captionsetup{type=figure}
    \includegraphics[width=0.95\linewidth]{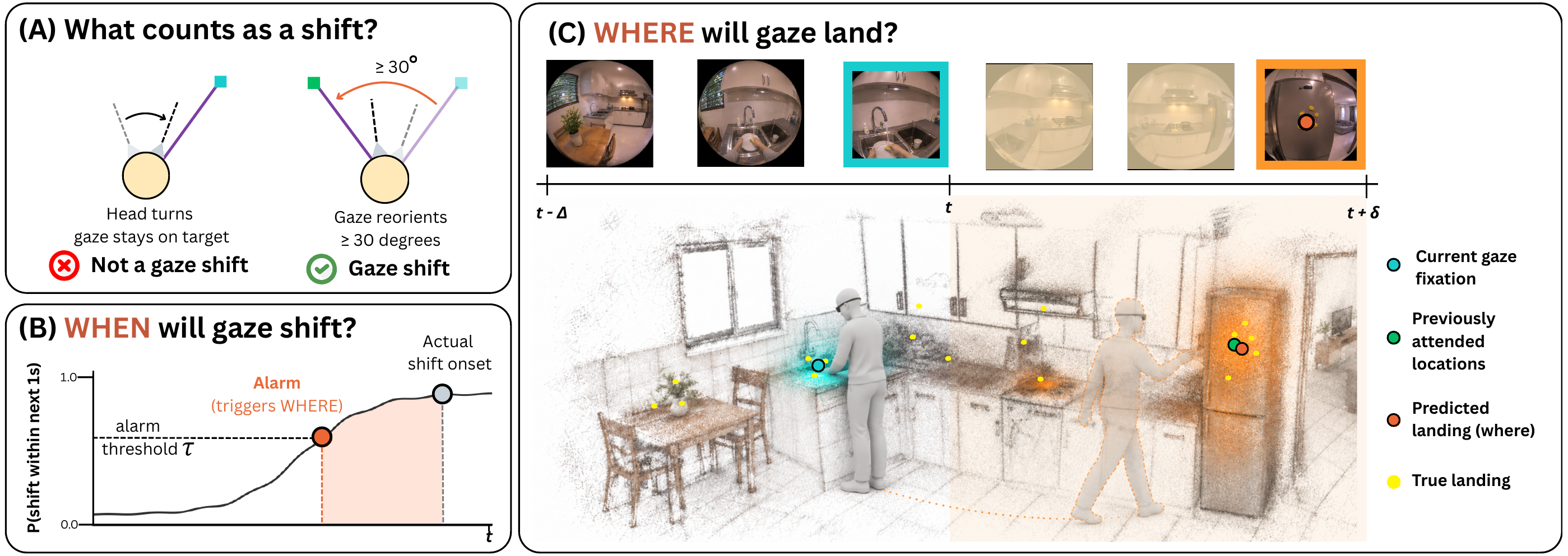}
    \vspace{-0.3em}
    \caption{\textbf{LookAhead anticipates when and where gaze will shift.} (A) World-referenced gaze distinguishes stable fixation during head turns from gaze shifts of at least $30^\circ$. (B) WHEN anticipates shift onset. (C) WHERE predicts the landing direction.}
    \label{fig:teaser}
    \vspace{0.8em}
\end{center}
}]

\begin{abstract}
Anticipating when and where a user's attention will shift can help wearable systems provide proactive assistance, infer user intent, and allocate sensing resources efficiently. Gaze is a rich behavioral signal for understanding visual attention. However, existing egocentric gaze forecasters tend to predict locations near the current fixation, often missing substantial shifts in attention. To address this, we establish a benchmark across three egocentric datasets.
We define attention shifts using world-referenced gaze, validate them against human annotations, and evaluate forecasting on held-out sessions.
We introduce LookAhead, a modular model inspired by mechanisms of human attention. It uses eye–head dynamics and spatial attention competition to predict when gaze will shift. To predict where it will land, LookAhead combines motion, a world-anchored memory of past fixations, and visual context using a gaze-centred spherical representation. LookAhead predicts shift onset with 0.70--0.80 AUROC and reduces landing error by 7.4--8.0$^\circ$ over the strongest gaze forecasters retrained on the task. End to end, it anticipates 24--30\% of shifts 0.3--0.8\,s ahead at five false alarms per minute, 1.8--2.5 times the rate of random alarms. We release shift annotations and code to establish a foundation for attention-shift forecasting.
\end{abstract}
\section{Introduction}
\label{sec:intro}
Wearable AI systems, such as smart glasses, have the potential to move beyond reactive assistance by anticipating what their wearers will do next. By predicting where a wearer will direct their attention, these systems could provide timely guidance during everyday activities,  deliver nudges when attention drifts away from a task, or selectively activate computationally expensive sensors~\cite{dissanayake2026interrupting, dissanayake2026looks, 106_huh2025vid2coach, 81_yousaf2024enhancing, yang2024amma, palmer2026beyond, mazzamuto2025gazing}. Central to these capabilities is the ability to anticipate changes in visual attention: \emph{when will the wearer look away from their current target, and where will they look next?}

Most research on gaze prediction has focused on \emph{where} gaze will be directed, progressing from saliency and scanpath models for static images~\cite{Itti_1998_TPAMI, Judd_2009_ICCV, Wang_2011_CVPR, Chen_2018_IJCAI, Kummerer_2022_JOV} to egocentric forecasters that predict future gaze in the image plane~\cite{zhang2017deep,zhang2018anticipating,lai2024listen} and, more recently, in 3D~\cite{yun2026gaze,ryan2026forecasting}. 
Although a few methods model fixation durations or attention switches in constrained settings~\cite{damelio2025tppgaze,steil2018forecasting}, existing egocentric forecasters do not explicitly anticipate when substantial gaze reorientations will occur. 
Existing gaze forecasters typically minimize average prediction error, favoring predictions near the current fixation while missing large shifts. For example, on Aria Everyday Activities~\cite{lv2024aria} dataset, 70\% of ground-truth sequences of ten future fixations contain a shift of at least $30^\circ$, but Ryan~\etal~\cite{ryan2026forecasting}, using a recent 3D gaze forecaster, predict such shifts in only 10\% of sequences. Yet anticipating these shifts is crucial for proactive assistance, enabling timely nudges and preparation of instructions or safety cues before attention moves.

Changes in attention often involve shifts in gaze, providing an observable signal of how overt visual attention moves through the environment. In this work, we introduce \emph{attention-shift forecasting}, a task that predicts \emph{when} a large gaze shift will occur and \emph{where} it will land. We operationalize attention shifts as substantial reorientations between stable fixations in world-referenced gaze direction, providing a measurable proxy for changes in overt visual attention involving both eye and head movements. We validate this definition against human annotations and object-level transitions, and establish a forecasting benchmark across three egocentric datasets: Aria Everyday Activities (AEA)~\cite{lv2024aria}, Aria Digital Twin (ADT)~\cite{pan2023aria}, and HD-EPIC~\cite{perrett2025hd}, with held-out environments and sessions.

A central question of our work is what information helps predict \emph{when} attention will shift and \emph{where} it will land. Inspired by biological models of gaze control and attentional priority~\cite{findlay1999model,fecteau2006salience,klein2000inhibition}, we introduce \emph{LookAhead}, a modular model that separates shift timing from landing prediction. It combines eye--head dynamics and spatial attention competition to predict \emph{when}, and motion, world-anchored attention memory, and visual context to predict \emph{where} on a gaze-centred sphere. By evaluating these components individually and jointly, we investigate which signals contribute to anticipating attention shifts in everyday activities.


Across three datasets, LookAhead achieves 0.70--0.80 AUROC for shift timing, outperforming existing gaze forecasters by 0.07--0.09, and reduces landing-direction error by 7--8$^\circ$ over the strongest task-retrained baselines. In end-to-end evaluation, it anticipates 24--30\% of shifts 0.3--0.8\,s before onset at five false alarms per minute, approximately twice the rate of random alarms. These findings demonstrate the potential of attention-shift forecasting for proactive wearable AI.

Our main contributions are:
\begin{enumerate}
    \item \textit{Attention-shift forecasting and benchmark.}
    We formulate a task that predicts when large gaze shifts occur and where they land, with a validated event definition and a benchmark across three egocentric datasets.

    \item \textit{LookAhead, an attention-inspired model.}
    We develop a modular model separating shift timing from landing prediction, inspired by eye--head coordination, spatial attention competition, and fixation history.

    \item \textit{Understanding attention-shift predictability.}
    We systematically examine which signals contribute to shift timing and landing prediction, and evaluate their effectiveness across prediction horizons and false-alarm budgets.
\end{enumerate}

\section{Related Work}
\label{sec:related}
\paragraph{Egocentric gaze forecasting and attention shifts.}
Early gaze models predicted saliency and fixation sequences in static images~\cite{Assens_2018_ECCV_Workshops, Chen_2018_IJCAI, Kummerer_2022_JOV}. Egocentric methods subsequently explored estimating gaze from observed video using task and action cues~\cite{huang2018predicting,huang2020mutual,li2021eye}. Gaze anticipation extends this to unseen future frames. Zhang~\etal~\cite{zhang2017deep,zhang2018anticipating} predict future visual content and gaze locations, while CSTS~\cite{lai2024listen} incorporates audio. Recent methods forecast 3D visual-span regions~\cite{yun2026gaze, cartella2025modeling} or sequences of future 3D fixations~\cite{ryan2026forecasting}. However, these methods often underrepresent large reorientations that are important for proactive assistance. Related work models fixation durations during image viewing~\cite{damelio2025tppgaze}, attention switches between a phone and its surroundings~\cite{steil2018forecasting}, or saccade endpoints after movement begins~\cite{arabadzhiyska2017saccade}. None directly addresses anticipating both the onset and destination of substantial gaze reorientations. Motivated by this, we formulate attention-shift forecasting around these events, using world-referenced gaze as an observable proxy for changes in overt visual attention.

\paragraph{Attention-inspired shift prediction.}
Biological accounts of gaze control suggest that interacting processes determine when gaze moves and where it lands~\cite{findlay1999model}. Three principles are particularly relevant to forecasting these shifts. First, large gaze reorientations involve coordinated eye and head movements~\cite{land2004coordination}, potentially providing early cues about shift timing. Second, attentional priority maps represent competition between candidate locations based on salience, task relevance, and selection history~\cite{fecteau2006salience,bisley2010attention}. Third, past attention influences future selection: recently attended locations may be suppressed through inhibition of return~\cite{klein2000inhibition}, while natural tasks often require repeated looks at relevant objects~\cite{land2001ways,hayhoe2005eye}. Existing scanpath models use fixation history within images~\cite{Chen_2018_IJCAI,Kummerer_2022_JOV}, while EgoEnv~\cite{nagarajan2023egoenv} represents the wearer's surroundings. Inspired by these principles, LookAhead models eye--head coordination and spatial competition for shift timing, and maintains a world-anchored memory of past fixations for landing prediction.  Its modular design allows us to examine how these biologically motivated components contribute to attention-shift forecasting.

\paragraph{Representing and anticipating gaze destinations.}
Image-plane gaze forecasters are limited to the camera view, while recent 3D methods predict visual-span regions~\cite{yun2026gaze} or future fixation points~\cite{ryan2026forecasting}. Xu~\etal~\cite{xu2018gaze} consider panoramic gaze but use future visual observations. Omnidirectional gaze prediction has also been explored for driving scenes~\cite{govil2026drivergaze360}. We instead represent possible landing directions on a gaze-centred sphere, allowing us to predict shifts beyond the current view and assign probabilities to candidate destinations. This distribution also enables ranking potential targets, connecting gaze forecasting to interaction anticipation. Since gaze often precedes object manipulation~\cite{land2001ways,hayhoe2005eye}, we examine whether predicted landing probabilities can identify objects likely to be interacted with next, without training an additional interaction predictor.

\section{Attention-Shift Forecasting}
\label{sec:tasknbenchmark}

\subsection{Task Formulation}
\label{sec:formulation}

\paragraph{Defining attention shifts.}
Fig.~\ref{fig:teaser}(a) illustrates how we distinguish gaze shifts from head movements. A wearer may turn their head while keeping their gaze on the same target, as the eyes move to compensate for the head rotation. To capture actual changes in viewing direction, we track gaze relative to the surrounding environment rather than the head. Given eye-in-head gaze direction $\mathbf{g}_t$ and head rotation $\mathbf{R}_t$, we compute world-referenced gaze as $\mathbf{w}_t=\mathbf{R}_t\mathbf{g}_t$. This allows us to identify when gaze moves to a new location, regardless of whether the movement comes from the eyes, the head, or both.
We then identify \emph{fixations}, periods when gaze remains stable, using the I-VT (Identification by Velocity Threshold) method~\cite{salvucci2000identifying}. We apply I-VT to world-gaze angular velocity, using a threshold of $75^\circ$/s and a minimum fixation duration of 150\,ms. We focus on large gaze reorientations and operationally define an \emph{attention shift} as a transition between two consecutive retained fixations whose mean world-gaze directions differ by at least $30^\circ$. This threshold distinguishes substantial reorientations from smaller changes near the current viewing direction~\cite{strasburger2011peripheral,yun2026gaze,stahl2001eye}. We define the shift onset $t_s$ as the end of the first fixation and its landing as the mean gaze direction of the next fixation.


\paragraph{Forecasting tasks.}
We formulate two complementary tasks. \emph{WHEN} predicts whether gaze will leave its current target within the next second. Given observations $\mathcal{H}_t$ up to time $t$, it estimates this probability every 0.1\,s:
\begin{equation}
p_t=P(t<t_s\leq t+1\mid\mathcal{H}_t).
\label{eq:when-task}
\end{equation}

\emph{WHERE} predicts a distribution over where gaze will land after the next shift, expressed relative to the wearer's head at the time of prediction.
We first evaluate WHERE independently of WHEN, assuming that a shift is about to occur. We make the prediction 0.3\,s before the actual shift begins, allowing us to measure how well the model anticipates its destination without errors in shift timing. We choose 0.3\,s because it provides an early prediction, before head movement begins for most shifts (86-90\%). We also evaluate other lead times to examine how prediction accuracy changes
(Sec.~\ref{sec:exp-lead}).
In end-to-end forecasting, the shift time is unknown. WHEN raises an alarm when its predicted probability crosses a threshold, and WHERE predicts the landing direction at that moment (Sec.~\ref{sec:joint}).

\begin{figure}[h]
    \centering
    \includegraphics[width=0.8\columnwidth]{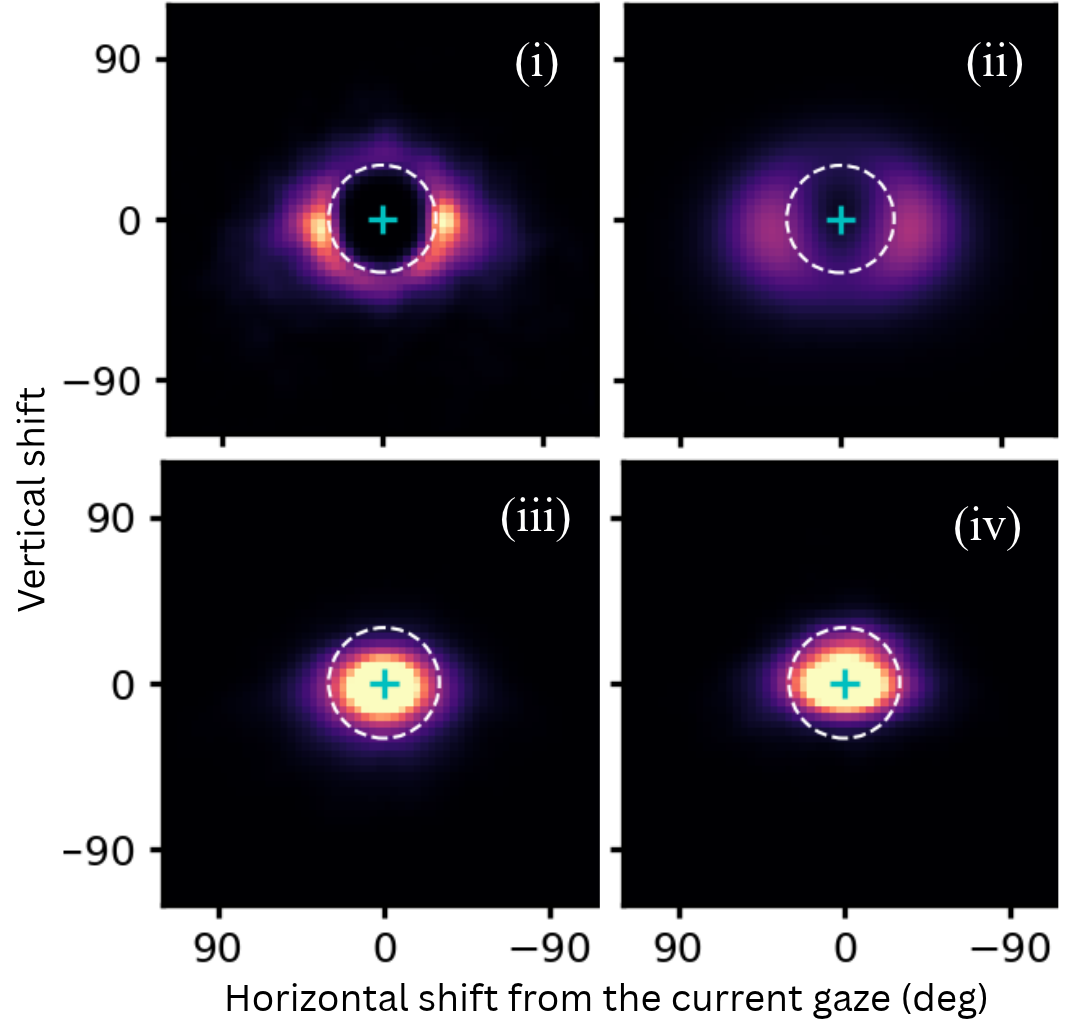}
    \caption{\textbf{Distribution of gaze-shift landing directions.}
    Ground-truth and predicted landing directions for ADT test shifts, expressed as angular offsets from current gaze ($+$). Brightness indicates probability mass on a shared scale; the dashed circle marks $30^\circ$.
    (i) Ground truth.
    (ii) LookAhead (motion only).
    (iii) EgoSpanLift~\cite{yun2026gaze}.
    (iv) Ryan~\etal~\cite{ryan2026forecasting}.
    Conventional forecasters (iii--iv) concentrate predictions near current gaze, unlike the shift-specific predictor (ii).}
    \label{fig:heat}
\end{figure}

\subsection{Ground-Truth Validation}
\label{sec:ground-truth}

\paragraph{Object-level validation.}
To assess whether large gaze shifts reflect meaningful changes in viewing targets, we examine object annotations in Aria Digital Twin (ADT)~\cite{pan2023aria}. Among shifts where both the fixation immediately before and the fixation immediately after the shift have annotated object targets ($n=2,639$), 95\% land on a different object, compared with 72\% of other fixation transitions ($n=9,388$). This supports using large gaze shifts as observable events for attention-shift forecasting.

\paragraph{Human-annotation validation.}
We validate our shift detector using human annotations from Gaze-in-Wild~\cite{kothari2020gaze}. We derive reference shifts from human-labelled fixations using the same event criteria. Our detector achieves F1 scores of 0.77 at 30\,Hz and 0.74 at 10\,Hz, compared with an inter-annotator F1 of 0.93. These results support the reliability of our shift detection method. Matching rules and threshold sensitivity are detailed in Supplementary Sec.~\ref{supp:validation}.

\begin{figure*}[t]
 \centering
 \includegraphics[width=0.95\textwidth]{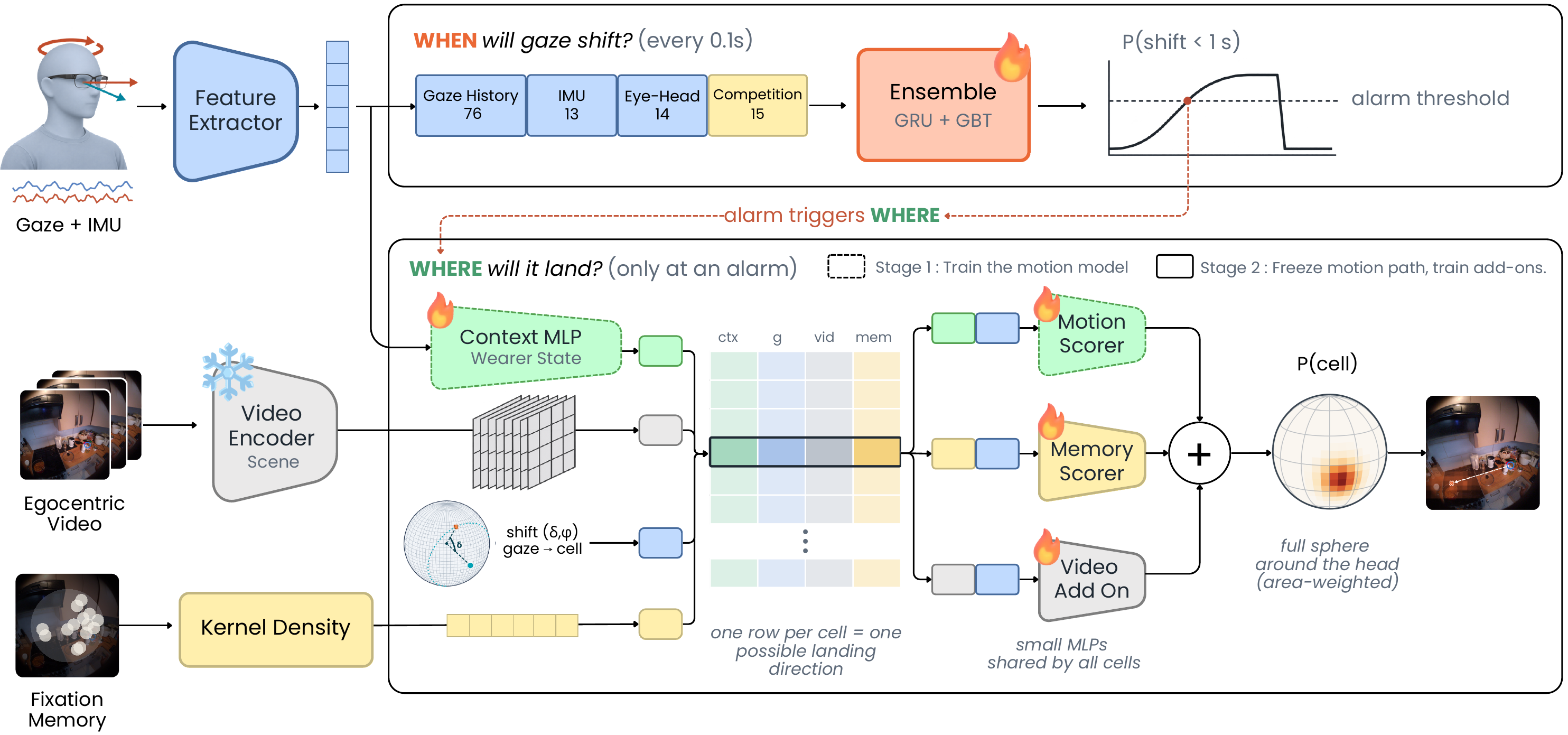}
 \caption{\textbf{LookAhead architecture.}
 A world-anchored priority map stores past fixations and provides spatial attention history to both predictors. \textbf{WHEN} (top) continuously estimates shift probability from eye--head dynamics and attention competition, without processing RGB frames. When an alarm is triggered, \textbf{WHERE} (bottom) predicts a distribution over 960 possible landing directions around the wearer. It combines motion, attention memory, and visual evidence from V-JEPA~2 using shared candidate scorers.}
 \label{fig:arch}
\end{figure*}

\paragraph{Why forecast shifts explicitly?}
Fig.~\ref{fig:heat} illustrates a limitation of conventional gaze forecasting. Ground-truth landing directions of large shifts lie predominantly away from the current gaze, whereas EgoSpanLift~\cite{yun2026gaze} and Ryan~\etal~\cite{ryan2026forecasting} concentrate much of their predicted gaze near the current fixation. In contrast, a shift-specific predictor assigns greater probability to directions away from the current gaze. This highlights the distinction between forecasting where gaze will remain and anticipating where it will move, motivating our shift-specific forecasting task.

\section{LookAhead}
\label{sec:methodology}





Inspired by the interacting WHEN and WHERE pathways of human gaze control~\cite{findlay1999model}, we introduce LookAhead, a modular architecture that separates shift timing from landing prediction (Fig.~\ref{fig:teaser} B \& C). WHEN uses eye--head dynamics and spatial attention competition to anticipate shift onset, while WHERE combines motion, attention history, and visual context to predict landing directions (Fig.~\ref{fig:arch}). This separation supports selective computation: the lightweight WHEN predictor runs continuously, while WHERE is invoked only when an alarm is raised. In this section, we detail the key modular components.

\subsection{World-Anchored Priority Map}
\label{sec:memory}

Visual attention is shaped by previously attended locations. For example, while cooking, a wearer may repeatedly look between ingredients, utensils, and the stove. Inspired by attentional priority and inhibition of return~\cite{fecteau2006salience,klein2000inhibition}, we build a world-anchored priority map that allows the model to learn revisitation and avoidance of recently attended locations.
For each fixation, we store its 3D gaze point in world coordinates using SLAM points. At query time, we project these locations into the current head frame, preserving attention history as the wearer moves. We represent this history using angular density maps at $10^\circ$ and $20^\circ$ bandwidths. Seven memory types capture accumulated attention, recency, previous shift landings, and recent fixations. Each is represented at both bandwidths, giving 14 learned channels. 
For HD-EPIC, we additionally maintain a fixed-capacity memory of 100 locations per kitchen across visits, capturing both previously attended locations and transitions between them. AEA and ADT use only within-recording memory. This allows us to study whether repeated visits provide useful context for future gaze shifts. 

\subsection{WHEN: Shift Onset Prediction}
\label{sec:when}

We keep WHEN lightweight by using eye--head dynamics and spatial attention competition, without directly processing RGB frames.

\paragraph{Motion and competition features.}
From the preceding 2\,s, we extract features describing fixation timing, recent shifts, and eye, head, and world-gaze motion, including IMU-derived head rotation and eye--head coordination. To capture competition between attention targets, we compare priority-map density at the current gaze with the strongest alternative location at least $30^\circ$ away. These features describe the current target, competing targets, and their relative priority.

\paragraph{Temporal predictor.}
We use two complementary models. Gradient-boosted trees learn from the motion and competition features, while a GRU captures temporal patterns in recent eye--head signals. We average their predicted probabilities:
\begin{equation}
p_t=\tfrac{1}{2}
\big(p_t^{\mathrm{tree}}+p_t^{\mathrm{GRU}}\big).
\label{eq:when-ensemble}
\end{equation}
Both use binary cross-entropy; the GRU stops early on held-out training recordings, and the trees stop early on a held-out 10\% of training samples.
Their outputs are converted into alarms using the protocol in Sec.~\ref{sec:exp-main}. 

\subsection{WHERE: Shift Landing Prediction}
\label{sec:where}

Predicting where gaze will land is challenging because several destinations may be plausible before a shift. We therefore score possible landing directions rather than predict a single location. WHERE combines recent motion, spatial attention history, and visual context.

\paragraph{Gaze-centred spherical representation.}
We divide the sphere around the head into $C=960$ candidate directions, with finer resolution in front of the wearer and coarser resolution toward the sides and behind (Supplementary Sec.~\ref{supp:training}). For each candidate $\mathbf{u}_c$, we describe the angular distance $\delta_c$ and direction $\phi_c$ of the shift relative to current gaze $\mathbf{g}$:
\begin{equation}
\delta_c=\arccos(\mathbf{u}_c^\top\mathbf{g}), \qquad
\phi_c=\operatorname{atan2}
(\mathbf{r}_c^\top\mathbf{e}_v,\mathbf{r}_c^\top\mathbf{e}_h),
\label{eq:shift-geo}
\end{equation}
where $\mathbf{r}_c$ is the component of $\mathbf{u}_c$ perpendicular to $\mathbf{g}$, and $\mathbf{e}_h,\mathbf{e}_v$ define the horizontal and vertical directions around current gaze. This gaze-centred geometry describes how far and in which direction gaze would move.

\paragraph{Additive evidence scoring.}
We encode recent eye--head motion into a context vector $h$. For each candidate, $m_c$ contains its priority-map features, while $v_c$ contains visual features from frozen V-JEPA~2~\cite{assran2025v}, extracted from the preceding 1.6\,s of video. Three shared scorers combine these sources:
\begin{equation}
s_c=f_{\mathrm{mot}}(g_c,h)
+f_{\mathrm{mem}}(g_c,m_c)
+f_{\mathrm{vid}}(g_c,v_c)+\log a_c,
\label{eq:score}
\end{equation}
where $g_c$ describes the candidate geometry and $a_c$ is its solid angle. The area term accounts for differences in cell size. We apply a softmax to obtain a distribution over landing directions:
\begin{equation}
P(c\mid\mathcal{H}_t)=
\frac{\exp(s_c)}{\sum_{j=1}^{C}\exp(s_j)}.
\label{eq:where-prob}
\end{equation}
Each scorer contributes evidence for a possible destination. Motion provides directional cues, memory captures previously attended locations, and video adds information about the visible scene. This allows WHERE to retain several plausible destinations before selecting the most likely landing direction.

\begin{table*}[h]
  \centering\small
  \setlength{\tabcolsep}{4.pt}
  \caption{\textbf{Comparison with gaze forecasters.} AEA: unseen locations; ADT: unseen sessions; HD-EPIC: unseen kitchens. Lead-time AUROC: shifts 0.3--1.3\,s ahead, at moments with no shift in the next 0.3\,s. x: not defined for the method. Baseline WHEN scores use each method's own query moments (every 0.5\,s); ours on the same moments changes by at most 0.005. $^\dagger$One WHEN model for both rows. $^\ddagger$Trained on AEA with the authors' recipe, applied unchanged to HD-EPIC; needs audio, which ADT lacks. $^\P$Our replication of the authors' training. $^\S$As trained: trained on AEA, applied unchanged; retrained: fine-tuned on each split. Training and readout details, 95\% CIs and further metrics in Sec.~\ref{supp:metrics}.}

  \begin{tabular}{l ccc ccc ccc ccc}
    \toprule
    & \multicolumn{6}{c}{WHEN (every 0.1\,s)} & \multicolumn{6}{c}{WHERE (0.3\,s before the shift)} \\
    \cmidrule(lr){2-7}\cmidrule(lr){8-13}
    & \multicolumn{3}{c}{AUROC $\uparrow$} & \multicolumn{3}{c}{Lead-time AUROC $\uparrow$} & \multicolumn{3}{c}{Median error ($^\circ$) $\downarrow$} & \multicolumn{3}{c}{Within $30^\circ$ (\%) $\uparrow$} \\
    \cmidrule(lr){2-4}\cmidrule(lr){5-7}\cmidrule(lr){8-10}\cmidrule(lr){11-13}
    Method & AEA & ADT & HD-EPIC & AEA & ADT & HD-EPIC & AEA & ADT & HD-EPIC & AEA & ADT & HD-EPIC \\
    \midrule
    Stay (current gaze) & x & x & x & x & x & x & 42.4 & 42.2 & 42.8 & 0 & 0 & 0 \\
    Timing only (trees) & .705 & .596 & .714 & .699 & .579 & .692 & x & x & x & x & x & x \\
    CSTS~\cite{lai2024listen}, as trained$^\ddagger$ & .632 & x & .637 & .619 & x & .626 & 37.2 & x & 39.6 & 41 & x & 39 \\
    Ryan~\cite{ryan2026forecasting}, as trained$^\P$ & .631 & .583 & .596 & .631 & .577 & .593 & 51.5 & 37.3 & 49.2 & 23 & 36 & 27 \\
    Ryan, retrained (sq. err)$^\dagger$ & .688 & .629 & .707 & .688 & .616 & .693 & 37.2 & 32.7 & 33.0 & 37 & 44 & 44 \\
    Ryan, retrained (dist. loss)$^\dagger$ & x & x & x & x & x & x & 38.8 & 31.1 & 31.9 & 39 & 48 & 48 \\
    EgoSpanLift~\cite{yun2026gaze}, as trained$^\S$ & .664 & .584 & .671 & .653 & .564 & .644 & 42.7 & 43.1 & 43.0 & 25 & 26 & 26 \\
    EgoSpanLift, retrained$^\S$ & .655 & .595 & .672 & .642 & .572 & .644 & 34.1 & 32.7 & 27.9 & 45 & 47 & 53 \\
    \midrule
    \textbf{Ours} & \textbf{.774} & \textbf{.701} & \textbf{.798} & \textbf{.746} & \textbf{.655} & \textbf{.744} & \textbf{26.1} & \textbf{23.2} & \textbf{20.5} & \textbf{55} & \textbf{59} & \textbf{62} \\
    \bottomrule
  \end{tabular}
  \label{tab:main}
\end{table*}

\paragraph{Training.}
We first train the motion scorer to learn a baseline landing distribution. We then freeze it and train the memory and video scorers as zero-initialized corrections, allowing them to refine the motion-based prediction. Both stages use cross-entropy with a soft target centred on the true landing direction ($\sigma=10^\circ$). We train standalone WHERE at a fixed 0.3\,s lead time and the joint model across 0.3--0.8\,s lead times. 


We optionally extend WHERE to predict target distance using eight radial bins per direction, yielding a joint distribution over landing direction and distance. Further details on feature extraction, memory construction, spherical geometry, training, and the 3D landing extension are provided in Supplementary Sec.~\ref{supp:training}.

\section{Experiments}
\label{sec:experiments}


\paragraph{Experimental setup.}
We evaluate LookAhead on unseen locations (AEA), sessions (ADT), and kitchens (HD-EPIC), using the protocols in Supplementary Sec.~\ref{supp:datasets}. Unless stated, \emph{Ours} refers to the full model. \textbf{Metrics.} WHEN is scored by AUROC, the probability that a moment before a shift ranks above a moment with no shift in the next second; lead-time AUROC counts only shifts 0.3--1.3\,s ahead and excludes moments within 0.3\,s of one, so detecting a movement that has already begun earns no credit. WHERE is scored by the median angle between the predicted and true landing directions, and by the share of shifts predicted within $30^\circ$.

\subsection{Comparison with Existing Gaze Forecasters}
\label{sec:exp-main}

\paragraph{WHEN: Can we predict upcoming shifts?}
For originally trained forecasters, we derive WHEN scores from predicted gaze displacement within the next second and WHERE predictions from the first fixation at least $30^\circ$ away, queried 0.3\,s before shift onset. We also retrain applicable baselines for our tasks while preserving their architectures and inputs, ensuring a fair comparison (Supplementary Sec.~\ref{supp:baselines}).
LookAhead achieves AUROC scores of 0.774, 0.701, and 0.798 on AEA, ADT, and HD-EPIC, outperforming existing gaze forecasters (Tab.~\ref{tab:main}). Importantly, this advantage is not limited to the moments just before a shift. When we exclude the final 0.3\,s before onset, AUROC remains between 0.655 and 0.746. This suggests that eye--head dynamics contain useful information about upcoming shifts before the movement becomes imminent. Event-balanced evaluation shows a similar trend (Sup. Sec.~\ref{supp:dense}).

\paragraph{WHERE: Can we predict where gaze will land?}
We evaluate landing prediction 0.3\,s before a known shift. Retaining the current gaze produces a median error of approximately $42^\circ$ across datasets. LookAhead reduces this to $26.1^\circ$, $23.2^\circ$, and $20.5^\circ$, outperforming the strongest task-retrained baselines by $7.4$--$8.0^\circ$ (Tab.~\ref{tab:main}).
The difference also reflects the forecasting objective. EgoSpanLift~\cite{yun2026gaze}, as originally trained, performs similarly to retaining the current gaze. Retraining improves its performance, but a gap remains. Even when Ryan~\etal~\cite{ryan2026forecasting} uses our distributional loss, LookAhead achieves lower landing error. These results support predicting the destinations of large shifts explicitly, rather than relying on future gaze trajectories or visual-span predictions.

\subsection{Understanding Contributions of Each Pathway}
\label{sec:exp-ablation}


\begin{table}[t]
  \centering
  \small
  \setlength{\tabcolsep}{4pt}
  \renewcommand{\arraystretch}{0.88}

  \caption{\textbf{WHERE ablations.} Median angular error
  ($^\circ$, lower is better) at 0.3\,s before shift onset.
  All variants are evaluated on identical shifts.
  $^*$Task-matched MLP baselines.}
  \label{tab:abl-where}
  \vspace{2pt}

  \begin{tabular}{lccc}
    \toprule
    \textbf{WHERE variants} & \textbf{AEA} & \textbf{ADT} & \textbf{HD-EPIC} \\
    \midrule
    \multicolumn{4}{l}{\emph{Head-frame (468 cells)}} \\
    \quad Motion & 33.9 & 32.5 & 25.9 \\
    \quad + Priority & 31.6 & 28.5 & 21.9 \\
    \quad + Video & 29.4 & 25.7 & 21.0 \\
    \addlinespace[1pt]
    \multicolumn{4}{l}{\emph{Gaze-centred (960 cells)}} \\
    \quad Motion & 31.9 & 30.2 & 25.7 \\
    \quad + Priority & 27.8 & 25.7 & 21.4 \\
    \quad + Video (\textbf{ours}) & \textbf{26.1} & \textbf{23.2} & \textbf{20.5} \\
    \midrule
    \multicolumn{4}{l}{\emph{Geometry and architecture controls}} \\
    Gaze-centred, 468 cells & 25.8 & 23.0 & -- \\
    Head-frame, 960 cells & 28.8 & 25.4 & 20.7 \\
    Flat MLP, motion$^*$ & 34.1 & 32.8 & 26.4 \\
    Flat MLP, full inputs$^*$ & 32.0 & 29.2 & 24.4 \\
    Ours + distance head & 25.7 & 22.7 & 20.6 \\
    Ryan~\etal, retrained & 38.8 & 31.1 & -- \\
    \quad + Our priority map & 36.2 & 28.3 & -- \\
    \bottomrule
  \end{tabular}
\end{table}

\paragraph{Why do attention memory and geometry matter?}
The world-anchored priority map substantially improves landing prediction. Adding memory reduces median landing error by $4.1$--$4.5^\circ$ across datasets, while video provides a further $0.9$--$2.5^\circ$ improvement (Tab.~\ref{tab:abl-where}). Adding the same priority map to Ryan~\etal{} also improves its predictions, suggesting that attention history is useful beyond our architecture.
Gaze-centred geometry provides a complementary benefit, reducing error by $2.7^\circ$ and $2.2^\circ$ on AEA and ADT, but only $0.2^\circ$ on HD-EPIC compared with head-frame geometry using the same 960 cells. HD-EPIC has roughly five times more training shifts, potentially allowing the head-frame model to learn these spatial relationships directly from data. A coarser gaze-centred grid performs similarly on AEA and ADT, suggesting that the gains are not simply due to resolution. Input-matched MLP baselines also perform worse, supporting shared candidate scoring.

\begin{table}[t]
  \centering\small
  \setlength{\tabcolsep}{4pt}
  \caption{\textbf{What WHEN needs.} Rows from ``Timing'' to ``Eye + head'' use trees on that input only. Competition taken from the wrong moment (60\,s earlier) hurts, so its gain is not the amount of memory but where it lies relative to the gaze.}
  \label{tab:abl-when}
  \vspace{2pt}
  \begin{tabular}{l ccc}
    \toprule
    WHEN, AUROC $\uparrow$ & AEA & ADT & HD-EPIC \\
    \midrule
    Timing only & .705 & .596 & .714 \\
    Camera only (no eye tracker) & .717 & .624 & .713 \\
    Head motion only & .735 & .641 & .751 \\
    Eye only & .725 & .636 & .735 \\
    Eye + head (76 features) & .759 & .676 & .779 \\
    \quad + IMU, eye--head coordination & .770 & .689 & .789 \\
    \quad + competition & .772 & .696 & .793 \\
    \quad + GRU, averaged (\textbf{ours}) & \textbf{.774} & \textbf{.701} & \textbf{.798} \\
    \midrule
    Competition from 60\,s earlier (control) & .766 & .684 & .788 \\
    Audio only & .536 & -- & .540 \\
    \bottomrule
  \end{tabular}
\end{table}

\paragraph{WHEN: What signals predict shift timing?}
Unlike landing prediction, shift timing can be forecast without RGB scene features. Eye--head dynamics outperform camera-only prediction by 0.04--0.07 AUROC, while audio alone performs near chance (Tab.~\ref{tab:abl-when}). This supports using a lightweight motion-based predictor for WHEN.
Attention competition adds a smaller but consistent benefit. The priority-map features improve AUROC by 0.002--0.007. Shifting the map by 60\,s makes performance worse than using no competition features, suggesting that its value comes from the relationship between current gaze and recent attention history.


\subsection{How Far Ahead Can We Predict Landing?}
\label{sec:exp-lead}

\begin{figure}[t]
    \centering
    \includegraphics[width=0.9\columnwidth]{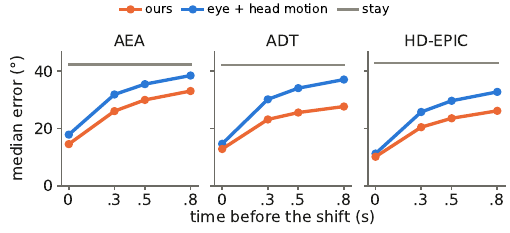}
    \caption{\textbf{Landing prediction across lead times.}
    Motion becomes less informative further before shift onset, while attention memory and visual context provide useful evidence at longer lead times.}
    \label{fig:lead}
\end{figure}

\begin{figure}[t]
    \centering
    \includegraphics[width=0.9\columnwidth]{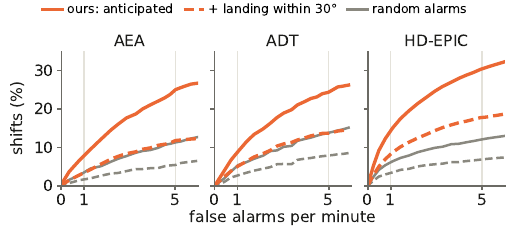}
    \caption{\textbf{End-to-end forecasting.}
    Percentage of shifts anticipated 0.3--0.8\,s before onset (solid) and also localized within $30^\circ$ (dashed), across false-alarm budgets. Grey curves show rate-matched random alarms.}
    \label{fig:e2e}
\end{figure}

An important question is whether WHERE can predict a destination before the wearer begins to move, rather than simply extrapolating an ongoing shift. As the prediction moves further before onset, motion-based landing error increases sharply (Fig.~\ref{fig:lead}). At 0.8\,s before onset, its error approaches that of retaining the current gaze. In contrast, LookAhead maintains a larger advantage over motion alone, reaching $5.4^\circ$, $9.4^\circ$, and $6.6^\circ$ on AEA, ADT, and HD-EPIC. This reveals a key difference between the two sources of information: motion becomes more useful as the shift approaches, while past attention and scene context help identify possible destinations earlier.

\subsection{End-to-End Forecasting and Proactive Assistance}

\label{sec:joint}

\begin{table}[t]
\centering
\small
\setlength{\tabcolsep}{3pt}
\caption{\textbf{End-to-end forecasting.} Percentage of shifts anticipated 0.3--0.8\,s before onset, with or without accurate landing prediction ($<30^\circ$). Random alarms are matched by rate. Median anticipation lead time is 0.5\,s. Video inference runs only at alarms rather than continuously at 600 queries/min.}
\label{tab:e2e}
\vspace{2pt}
\begin{tabularx}{\columnwidth}{@{}>{\raggedright\arraybackslash}X ccc@{}}
\toprule
& \textbf{AEA} & \textbf{ADT} & \textbf{HD-EPIC} \\
\midrule
\multicolumn{4}{@{}l}{\emph{5 false alarms/min}} \\
\quad Anticipated: ours (\%) & \textbf{24.6} & \textbf{24.3} & \textbf{30.3} \\
\quad Anticipated: random (\%) & 10.8 & 13.8 & 12.0 \\
\quad + landing within $30^\circ$: ours (\%) & \textbf{11.7} & \textbf{13.7} & \textbf{17.7} \\
\quad + landing within $30^\circ$: random (\%) & 5.1 & 7.9 & 6.8 \\
\quad Video runs/min & 11.5 & 14.8 & 12.9 \\
\addlinespace
\multicolumn{4}{@{}l}{\emph{1 false alarm/min}} \\
\quad Anticipated: ours (\%) & \textbf{7.5} & \textbf{8.4} & \textbf{14.2} \\
\quad Anticipated: random (\%) & 3.5 & 4.4 & 5.9 \\
\quad + landing within $30^\circ$: ours (\%) & \textbf{3.2} & \textbf{4.9} & \textbf{8.2} \\
\quad + landing within $30^\circ$: random (\%) & 2.0 & 2.5 & 3.4 \\
\quad Video runs/min & 3.5 & 4.6 & 6.2 \\
\bottomrule
\end{tabularx}
\end{table}

\begin{figure*}[t]
    \centering
    \includegraphics[width=0.95\textwidth]{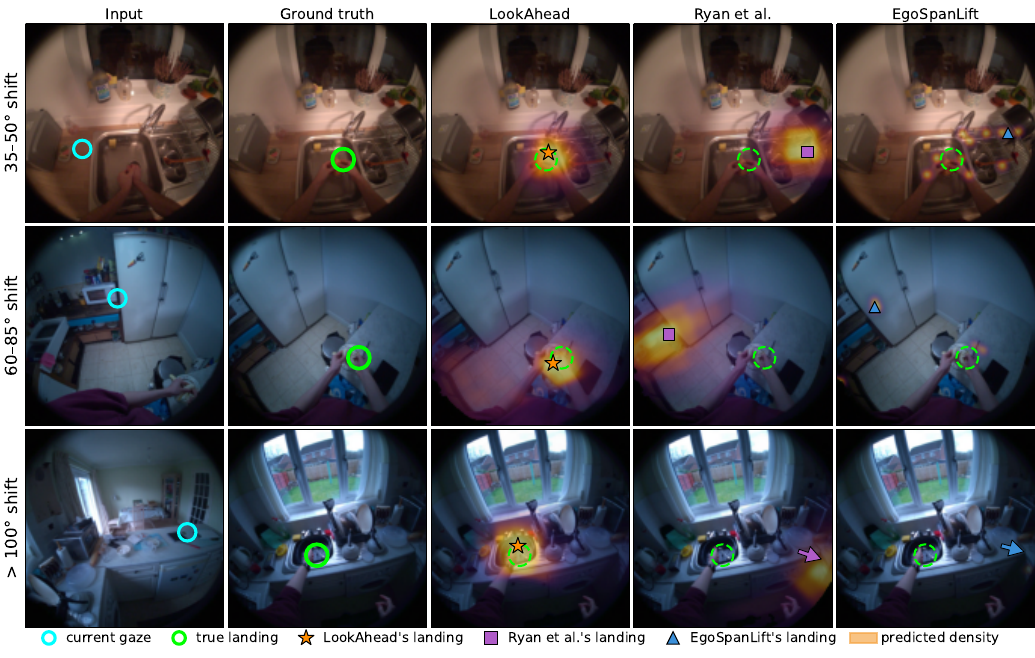}
    \caption{\textbf{Landing predictions for increasingly large gaze shifts}
    (HD-EPIC, unseen kitchens).
    Input frames are captured 0.3\,s before shift onset; ground-truth frames show the true landing. Heatmaps indicate predicted landing density, and markers show each model's most likely direction (arrows indicate out-of-view predictions). Ryan~\etal\ and EgoSpanLift are task-retrained. LookAhead achieves errors of $2^\circ$, $4^\circ$, and $9^\circ$, compared with $34$--$97^\circ$ for the baselines. Examples are selected where LookAhead's error is below $15^\circ$; aggregate results appear in Tab.~\ref{tab:main}.}
    \label{fig:qual}
\end{figure*}

\paragraph{Qualitative landing predictions.}
Fig.~\ref{fig:qual} illustrates landing predictions for shifts of increasing size. LookAhead identifies destinations that are far from the current gaze, including large reorientations where the retrained baselines predict incorrect directions. These are selected examples; aggregate performance is reported in Tab.~\ref{tab:main}.

\paragraph{Joint forecasting.}
We next evaluate LookAhead without access to the true shift time. WHEN triggers WHERE at each alarm, and a shift is anticipated only if the alarm arrives 0.3--0.8\,s before onset. At five false alarms per minute, LookAhead anticipates 24.6\%, 24.3\%, and 30.3\% of shifts on AEA, ADT, and HD-EPIC, respectively, achieving 1.8--2.5 times the recall of rate-matched random alarms (Fig.~\ref{fig:e2e}, Tab.~\ref{tab:e2e}). Among these anticipated shifts, roughly half also have landing predictions within $30^\circ$ of the true destination. At one false alarm per minute, anticipation recall drops to 8--14\%. These results show that joint forecasting is feasible, although anticipating shifts early and reliably remains challenging.


\paragraph{Relevance to proactive assistance.}
Early predictions could help wearable assistants prepare information, allocate sensing resources, or anticipate upcoming interactions. We evaluate whether predicted gaze destinations can identify objects about to be picked up on HD-EPIC, using predictions made 0.3\,s before shift onset. Among objects $30$--$60^\circ$ from current gaze, LookAhead ranks the next interacted object first in 21\% of cases (41\% top-3), compared with 15\% (30\% top-3) for a task-retrained gaze forecaster. This suggests that forecasted attention provides useful cues for interaction anticipation, although practical deployment requires reliable shift-onset prediction. We further discuss this in Supplementary Sec.~\ref{supp:pickup}.

\section{Limitations and Conclusion}
\label{sec:limitations}
\label{sec:conclusion}

\paragraph{Limitations.}
Our benchmark focuses on large gaze shifts ($\geq30^\circ$), although smaller changes in attention may also matter. Only HD-EPIC includes repeated visits to the same environment, limiting our ability to evaluate long-term attention memory. Generalization is constrained by the available environments, including a single apartment in ADT, and landing prediction remains less accurate outside the camera view. Early anticipation also remains challenging, particularly at low false-alarm rates.

\paragraph{Conclusion.}
We introduce attention-shift forecasting, a task that predicts when large gaze shifts will occur and where they will land, supported by a validated benchmark across three egocentric datasets. Inspired by human gaze control, LookAhead separates shift timing and landing prediction through modular, biologically motivated components. Our ablations reveal that different signals contribute to each task. Eye--head dynamics predict shift timing without video, while world-anchored attention memory consistently improves landing prediction. Gaze-centred geometry offers greater benefits on the smaller datasets, suggesting its value when training data is limited, while visual context further improves landing accuracy. Spatial competition provides smaller gains for timing.
Overall, LookAhead reduces landing error by $7$--$8^\circ$ over the strongest task-retrained forecasters and anticipates 24--30\% of shifts at five false alarms per minute. While reliable early anticipation remains an open challenge, our benchmark and findings provide a foundation for future attention-aware wearable systems.

\section*{LLM Usage Statement}

We used OpenAI's ChatGPT (GPT-6) to assist with language refinement, manuscript organization, and presentation of results. The manuscript was initially drafted and subsequently revised by the authors. Claude Opus 5.5 was used to assist with code generation, with all generated code reviewed by the authors. Research hypotheses, biological motivation, methodology, and experimental design were developed by the authors. Figures were primarily created by the authors, with limited AI assistance for selected visual elements and icons; plots were generated programmatically. All experimental results and scientific claims were reviewed and verified by the authors, who take full responsibility for the work.

{
    \small
    \bibliographystyle{ieeenat_fullname}
    \bibliography{main}
}


\clearpage
\setcounter{page}{1}
\maketitlesupplementary

This supplement accompanies the main paper and the anonymised code. We provide dataset statistics and preprocessing (Sec.~\ref{supp:datasets}), validation of the shift definition against human annotations
(Sec.~\ref{supp:validation}), analysis of head movement preceding shifts (Sec.~\ref{supp:head}), model implementation and computational cost (Sec.~\ref{supp:model}), baseline configurations (Sec.~\ref{supp:baselines}), and additional experimental results (Sec.~\ref{supp:metrics}).
The accompanying code includes shift detection, benchmark generation, LookAhead training and evaluation, and evaluation protocols for WHEN, WHERE, and end-to-end forecasting. 



\section{Datasets}
\label{supp:datasets}
\begin{table}[h]
\centering
\small
\caption{\textbf{Benchmark datasets.} Dataset statistics and evaluation splits. Attention shifts are defined as gaze reorientations of at least $30^\circ$ between consecutive fixations.}
\setlength{\tabcolsep}{3pt}
\begin{tabularx}{\columnwidth}{@{}>{\raggedright\arraybackslash}X ccc@{}}
\toprule
& \textbf{AEA} & \textbf{ADT} & \textbf{HD-EPIC} \\
\midrule
Setting & Homes & Apartment & Kitchens \\
Places & 5 & 1 & 9 \\
Recordings & 143 & 184 & 153 \\
Duration (h) & 7.5 & 4.8 & 39.6 \\
Gaze sampling (Hz) & 10 & 10 & 10 \\
Fixations & 28,796 & 23,411 & 140,324 \\
Attention shifts & 6,529 & 6,187 & 29,762 \\
Shifts/min & 14.4 & 21.4 & 12.5 \\
Median shift ($^\circ$) & 42.4 & 42.1 & 42.9 \\
Median head rotation ($^\circ$) & 26.0 & 24.2 & 31.0 \\
WHEN queries & 267,134 & 166,604 & 1,409,474 \\
Held-out split & Location & Session & Kitchen \\
\bottomrule
\end{tabularx}

\label{tab:datasets}
\end{table}

Table~\ref{tab:datasets} summarises the dataset statistics and evaluation splits. Gaze is sampled at 10\,Hz across all datasets: natively for AEA and subsampled from 30\,Hz and 60\,Hz for ADT and HD-EPIC, respectively. Head poses are obtained from MPS SLAM for AEA and ADT, and multi-session SLAM for HD-EPIC, providing a shared coordinate frame across visits to each kitchen. 3D gaze points are derived from semi-dense SLAM points along the gaze ray.
For ADT, shift labels are generated using ground-truth head poses at 10\,Hz, with SLAM poses rigidly aligned to the ground-truth coordinate frame. Labels generated using SLAM and ground-truth poses agree with an F1 of 0.99 at 30\,Hz. Concurrent recordings from the same two-person session are assigned to the same fold.

\section{Validating the Shift Definition}
\label{supp:validation}
\begin{table}[h]
  \centering\small
   \caption{\textbf{Agreement with human-labelled shifts} (Gaze-in-Wild, $75^\circ$/s). Any-overlap matching; with one-to-one matching at 150\,ms: 0.77 (30\,Hz) and 0.74 (10\,Hz). Downsampling the human labels alone limits one-to-one F1 to 0.94 (30\,Hz) and 0.79 (10\,Hz). $^\dagger$At 10\,Hz a 100\,ms hold filters nothing.}
  \begin{tabular}{l ccc}
    \toprule
    Minimum hold & F1, 30\,Hz & F1, 10\,Hz & Coder vs.\ coder \\
    \midrule
    100\,ms & 0.86 & 0.76$^\dagger$ & 0.94 \\
    \textbf{150\,ms} & \textbf{0.77} & \textbf{0.76} & 0.93 \\
    200\,ms & 0.69 & 0.66 & 0.94 \\
    250\,ms & 0.62 & 0.58 & 0.89 \\
    300\,ms & 0.53 & 0.41 & 0.89 \\
    \bottomrule
  \end{tabular}
 
  \label{tab:validation}
\end{table}

As our benchmark datasets lack human annotations of gaze events, we validate the shift detector on Gaze-in-Wild~\cite{kothari2020gaze}, which provides frame-level human annotations of gaze events during head-free everyday activities (37 trials, 16 participants), alongside eye-in-head gaze and head pose. This enables validation of world-referenced gaze shifts under head-free viewing conditions.

\textbf{Protocol.} We compute world-referenced gaze from the recorded eye and head signals, downsample to 30 and 10\,Hz, and apply our detector unchanged (I-VT threshold of $75^\circ$/s, minimum fixation duration of 150\,ms, and minimum shift angle of $30^\circ$). Reference shifts are derived from human-labelled fixations using the same duration, angle and temporal-gap criteria, isolating differences in fixation detection. Detected and reference shifts are matched one-to-one when their landing fixations overlap within $\pm0.1$\,s.

\textbf{Results.} The detector achieves an F1 of 0.77 at 30\,Hz and 0.74 at 10\,Hz, compared with an inter-coder agreement of 0.93. Downsampling the human annotations alone reduces agreement to 0.94 at 30\,Hz and 0.79 at 10\,Hz. At 10\,Hz, the detector therefore achieves an F1 within 0.05 of the downsampled human-label reference. Shift onsets at 10\,Hz are a median of 33\,ms later than at 30\,Hz.

\textbf{Choice of parameters.} Among the evaluated velocity thresholds, $75^\circ$/s achieves the highest agreement with human annotations after downsampling. The conventional screen-based threshold of $30^\circ$/s tends to fragment fixations during head movement due to higher world-gaze velocities in head-free viewing. We use the same minimum fixation duration at both sampling rates. At 10\,Hz, a 100\,ms threshold corresponds to a single sample and imposes no duration constraint (Tab.~\ref{tab:validation}), making 150\,ms the shortest evaluated threshold that enforces one. Longer durations reduce agreement at both sampling rates. Although a 100\,ms threshold yields higher agreement at 30\,Hz (F1 0.86 vs.\ 0.77), we retain 150\,ms for consistency across sampling rates. We favour an angular rather than a 3D-speed criterion~\cite{ryan2026forecasting}, as a fixed metric speed corresponds to different angular velocities depending on target distance.

\section{Head Movement Before a Shift}
\label{supp:head}

\begin{figure*}[t]
  \centering
  \includegraphics[width=\linewidth]{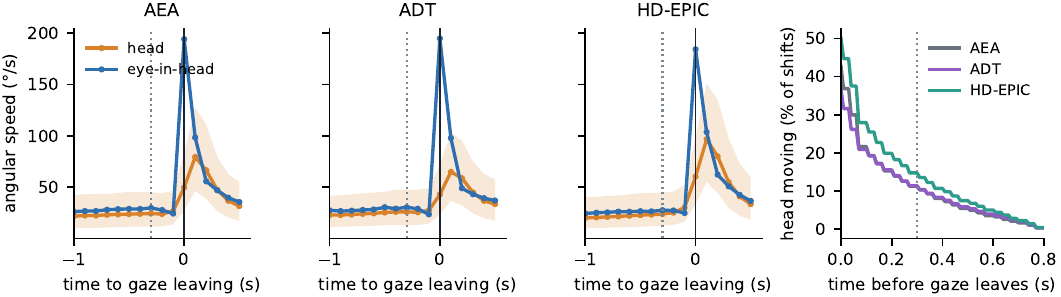}
  \caption{\textbf{Head and eye movement around a shift.} Left three panels: median head and eye-in-head angular speed, aligned to the moment gaze leaves the fixation (solid line); shading: interquartile range of head speed; dotted line: the WHERE query, 0.3\,s before. Right: share of all shifts whose head is already moving at each time before the shift.}
  \label{fig:head-onset}
\end{figure*}

To assess whether forecasting relies on head movements already underway, we measure head-movement onset relative to the moment gaze leaves the fixation (Fig.~\ref{fig:head-onset}). This is particularly relevant to WHERE, which is queried 0.3\,s before shift onset, and WHEN, which aims to provide early warnings. Head-movement onset is identified by tracing backwards from the peak head speed within $[-0.2, 0.5]$\,s to the first sample exceeding the pre-shift baseline (mean over $[-1.5, -0.8]$\,s) by three standard deviations and at least $10^\circ$/s.

Detectable head movement accompanies 68\% (AEA), 63\% (ADT) and 71\% (HD-EPIC) of shifts. When present, head movement begins a median of 0.03\,s (AEA, ADT) and 0.07\,s (HD-EPIC) before gaze leaves the fixation, with interquartile ranges of $-0.17$ to $+0.07$\,s and $-0.23$ to $+0.03$\,s, respectively. Eye speed peaks at shift onset, whereas head speed peaks approximately 0.1\,s later. At 0.3\,s before shift onset, head movement is already underway in only 11\% (AEA), 11\% (ADT) and 15\% (HD-EPIC) of shifts.

WHERE error is not consistently lower for shifts with head movement already underway at the query ($29.6^\circ$, $22.0^\circ$ and $23.1^\circ$, compared with $26.1^\circ$, $23.2^\circ$ and $20.5^\circ$ across all shifts). WHEN also retains above-chance discrimination at queries without detectable head movement (AUROC 0.779, 0.704 and 0.771). These results indicate that forecasting performance is not solely explained by extrapolating ongoing head movements.

\begin{table*}[!htbp]
  \centering\small
  \setlength{\tabcolsep}{4pt}
  \caption{Extended WHEN and WHERE results with confidence intervals. Confidence intervals are obtained by bootstrapping recordings. Best of 3: three guesses at least $30^\circ$ apart.}
  \label{tab:where-full}
  \vspace{2pt}
  \begin{tabular}{ll ccccc}
    \toprule
    & WHERE, 0.3\,s before the shift & Median error [95\% CI] & Within $15^\circ$ & Within $30^\circ$ & Best of 3 & In view / out of view \\
    \midrule
    AEA & Stay & 42.4 [41.7, 43.3] & 0\% & 0\% & -- & 39.6 / 76.0 \\
        & Ryan~\etal, retrained (squared error) & 37.2 [35.6, 38.5] & 9\% & 37\% & -- & 32.4 / 76.0 \\
        & Ryan~\etal, retrained (distribution) & 38.8 [37.3, 40.4] & 16\% & 39\% & 20.9 & 33.3 / 72.3 \\
        & Ours & \textbf{26.1} [24.1, 28.3] & \textbf{32\%} & \textbf{55\%} & \textbf{14.9} & \textbf{21.9} / \textbf{59.6} \\
    \midrule
    ADT & Stay & 42.2 [41.7, 42.7] & 0\% & 0\% & -- & 39.6 / 71.0 \\
        & Ryan~\etal, retrained (squared error) & 32.7 [31.5, 33.7] & 13\% & 44\% & -- & 29.1 / 60.4 \\
        & Ryan~\etal, retrained (distribution) & 31.1 [30.0, 32.0] & 22\% & 48\% & 16.9 & 28.6 / \textbf{47.1} \\
        & Ours & \textbf{23.2} [22.2, 24.0] & \textbf{34\%} & \textbf{59\%} & \textbf{13.9} & \textbf{20.6} / 48.5 \\
    \midrule
    HD-EPIC & Stay & 42.8 [42.4, 43.3] & 0\% & 0\% & -- & 39.2 / 71.3 \\
        & Ryan~\etal, retrained (squared error) & 33.0 [32.1, 33.9] & 16\% & 44\% & -- & 28.0 / 56.4 \\
        & Ryan~\etal, retrained (distribution) & 31.9 [30.8, 33.1] & 23\% & 48\% & 17.3 & 26.2 / 52.3 \\
        & Ours & \textbf{20.5} [19.6, 21.4] & \textbf{39\%} & \textbf{62\%} & \textbf{13.1} & \textbf{16.6} / \textbf{45.4} \\
    \midrule
    & WHEN (ours) & AUROC [95\% CI] & AP ($\times$ base rate) & & & \\
    \midrule
    AEA & & .774 [.756, .792] & .458 (2.2$\times$) & & & \\
    ADT & & .701 [.692, .712] & .530 (1.6$\times$) & & & \\
    HD-EPIC & & .798 [.791, .804] & .523 (2.7$\times$) & & & \\
    \bottomrule
  \end{tabular}
\end{table*}

\section{Model Details}
\label{supp:model}

\paragraph{WHEN features.}
WHEN uses four feature groups. \emph{Motion (76):} timing (4: time in fixation, time since the last shift, number of shifts in the last 10\,s, and last shift magnitude); eye (25: eye-in-head speed over 20 steps, azimuth, elevation, eccentricity, and displacement over 0.5 and 1\,s); head and world gaze (47: head and world-gaze speeds over 20 steps each, yaw/pitch/roll rate, and head and world-gaze displacements over 0.5 and 1\,s). \emph{IMU (13):} head turning speed averaged over 20--500\,ms, acceleration, peak speed, rise from rest, per-axis angular velocity, and linear speed. \emph{Eye--head coordination (14):} eye position multiplied by head rotation rate, eye and gaze speed relative to head speed, and eccentricity multiplied by head speed. \emph{Competition (15/20):} for each memory channel, density at the current gaze, maximum density and proportion of density at least $30^\circ$ away, their log ratio, and log total density.

\paragraph{WHEN models.}
We combine histogram gradient-boosted trees (300 iterations, learning rate 0.05) with a two-layer GRU (hidden dimension 64, dropout 0.1). The GRU processes 20 steps of nine signals (eye azimuth, elevation and speed, head speed, world-gaze speed, head yaw/pitch/roll rate, and validity). Its output is concatenated with a 64-dimensional MLP embedding of the feature vector, followed by a 128--64--1 MLP and sigmoid activation. The network is trained using binary cross-entropy and AdamW ($10^{-3}$), with early stopping on 10\% of the training recordings. We average the probabilities from both branches and sweep thresholds on the evaluation data to obtain target false-alarm rates, matching random alarms to the same rates.

\paragraph{Priority map.}
\label{supp:memory}
We represent attention history using angular Gaussian kernel densities at two widths ($10^\circ$, $20^\circ$), transformed as $\log(d+10^{-4})-\log 10^{-4}$. Seven history channels encode all previous fixations within the current visit, with and without recency weighting ($e^{-\text{age}/20\,\text{s}}$), past shift landings, each of the three most recent fixations, and the last shift's origin ($K=14$). All channels use only fixations observed before the query.

For HD-EPIC, we additionally maintain a cross-visit store of 100 places. A fixation within 0.2\,m of a stored place reinforces it; otherwise, it replaces the least frequently used place, with counts decaying over a 30-minute time constant. The store adds slot density and replayed transitions at both kernel widths, together with log cue strength and replayed mass ($K=20$ in total). Recordings within each kitchen are processed chronologically, so the store contains only observations from earlier visits and the current visit up to the query.

\paragraph{Contribution of priority-map channels.}
\label{supp:mem-abl}
\begin{table}[h]
  \centering\small
  \setlength{\tabcolsep}{3.5pt}
  \caption{\textbf{Priority-map channels} (memory add-on without video; both kernel widths kept). Median landing error ($^\circ$) and share of shifts predicted within $30^\circ$ (\%). $-$: one channel, or the group of the last three fixations, removed.}
  \begin{tabular}{l cc cc}
    \toprule
    & \multicolumn{2}{c}{AEA} & \multicolumn{2}{c}{ADT} \\
    \cmidrule(lr){2-3}\cmidrule(lr){4-5}
    Priority map & Median & ${<}30^\circ$ & Median & ${<}30^\circ$ \\
    \midrule
    None (motion only) & 31.9 & -- & 30.2 & -- \\
    All seven channels & 27.8 & 52.5 & 25.7 & 55.6 \\
    \quad $-$ recency weighting & 27.9 & 52.4 & 26.0 & 55.7 \\
    \quad $-$ past landings & 27.6 & 52.5 & 26.0 & 55.6 \\
    \quad $-$ last three fixations & 28.0 & 51.9 & 26.1 & 55.4 \\
    \quad $-$ last shift's origin & 27.7 & 52.4 & 25.7 & 55.5 \\
    Visit fixations only & 29.3 & 50.8 & 27.0 & 54.0 \\
    \bottomrule
  \end{tabular}
  
  \label{tab:mem-abl}
\end{table}

We examine the contribution of individual history channels on AEA and ADT (Tab.~\ref{tab:mem-abl}). Fixation history alone reduces median landing error by $2.6^\circ$ and $3.2^\circ$, respectively, while the full map achieves reductions of $4.1^\circ$ and $4.5^\circ$. Thus, the more specific history channels contribute a further $1.3$--$1.5^\circ$ improvement.

Removing any individual channel or the three recent-fixation channels together changes median error by at most $0.4^\circ$. The recent-fixation channels, which allow the model to represent short-term revisitation or inhibition of return, have the largest effect ($0.2^\circ$ on AEA and $0.4^\circ$ on ADT). The last shift's origin provides no measurable benefit in the presence of the remaining channels. These results suggest that the history channels are partly redundant but collectively improve landing prediction.

\begin{figure*}[t]
    \centering
    \includegraphics[width=\textwidth]{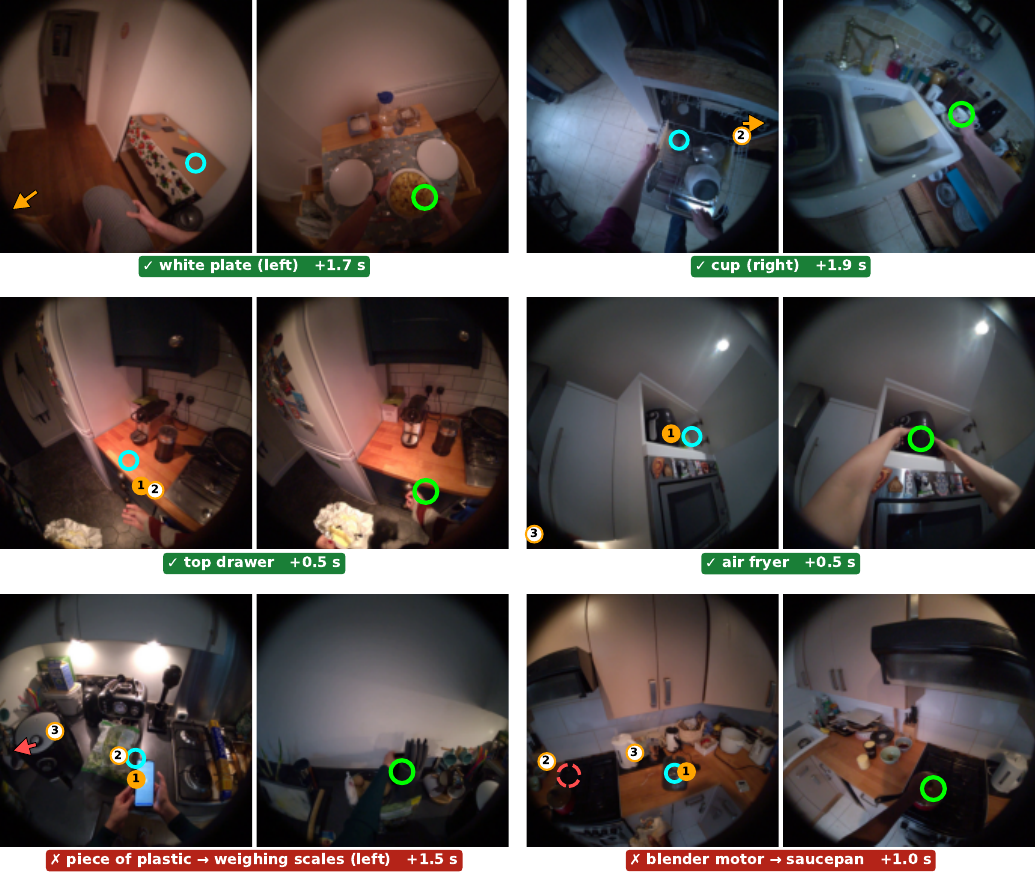}
    \caption{\textbf{Next object picked up} (HD-EPIC, unseen kitchens). Each pair: the frame at the WHERE question (0.3\,s before a shift) and the frame when the object is picked up. Left: the current gaze (cyan ring) and the ranker's three most likely objects (numbered; an arrow at the edge when the first is outside the frame); when the first is wrong, the object actually picked up (red dashed ring). Right: the object picked up (green ring). Boxes: the ranker's first object (green: correct; red: wrong, then the object picked up), with the time until the pick-up; ``(left)''/``(right)'': outside the frame. Rows: the forecast finds an object not looked at yet (the ranker without the WHERE forecast misses it); both rankers find an object already looked at; both miss. Examples are drawn at random within each kind.}
    \label{fig:supp-pickup}
\end{figure*}

\paragraph{WHERE network.}
\label{supp:training}
WHERE scores 960 directions over the full sphere, discretised into 40 azimuth and 24 elevation bins. Azimuth edges are placed at $0$, $\pm5,\ldots,\pm55^\circ$, and $\pm65,\ldots,\pm115^\circ$, with three $21.7^\circ$ bins on each side covering the rear. Elevation edges occur every $5^\circ$ up to $\pm50^\circ$, followed by $\pm70^\circ$ and $\pm90^\circ$. This provides finer resolution in front and coarser resolution towards the sides, rear, and poles. Shift direction $\phi_c$ is measured in the tangent plane at the current gaze, from the horizontal direction $\mathbf{e}_h$ towards the upward direction $\mathbf{e}_v$ (Eq.~\ref{eq:shift-geo}).

The motion context network maps 76 standardised motion features and the current gaze azimuth and elevation through a $78\to64\to64$ MLP with GELU and dropout 0.2. The motion scorer maps $[g_c,h]\to128\to64\to1$, and the memory add-on maps $[m_c/5,g_c]\to16\to1$.

For visual context, frozen V-JEPA~2-L encodes 16 frames at $256^2$ resolution into $8\times16\times16$ tokens of dimension 1024. We average the final two temporal slots to represent the current moment. The patch path retrieves the token at each cell's projected image position and maps $1024\to32\to8\to1$, masking cells outside the camera view. The summary path averages all tokens, projects them to 16 dimensions, and maps the concatenated cell features and visual embedding through $[g_c,16]\to16\to1$.

\paragraph{Training and inference.}
We train WHERE in two stages. Stage 1 trains the motion model using AdamW (learning rate $10^{-3}$, weight decay $10^{-3}$, batch size 128) for up to 60 epochs with patience 6. Stage 2 freezes the motion model and trains the memory and video add-ons (weight decay $10^{-2}$, up to 40 epochs, patience 5). Their final layers are zero-initialised to preserve the initial motion prediction. Both stages use the area-aware soft target $q_c\propto a_c\exp[-\theta(c,\mathbf{y})^2/(2\sigma^2)]$, with $\sigma=10^\circ$. Predictions are averaged across three seeds.

At inference, cells are ranked by probability density $p_c/a_c$ to account for unequal cell areas. The top prediction is refined using the probability-weighted mean direction within $15^\circ$. For best-of-three evaluation, predictions are separated by at least $30^\circ$. For end-to-end forecasting, WHERE is trained across lead times of 0.3--0.8\,s and queried at WHEN alarms.

\paragraph{Effect of two-stage training.}
With memory alone, joint training achieves lower median landing errors than the two-stage approach ($27.1^\circ$/$24.9^\circ$ vs.\ $27.8^\circ$/$25.7^\circ$ on AEA/ADT). With video, however, the two-stage approach performs better ($26.1^\circ$/$23.2^\circ$ vs.\ $27.8^\circ$/$23.4^\circ$). The larger improvement on AEA suggests that freezing the motion model may reduce overfitting to visual context from training environments, supporting the additive integration of memory and video.

\paragraph{Distance prediction.}
The optional distance head extends each direction with eight radial bins: an initial bin covering distances up to 0.4\,m, followed by seven logarithmically spaced bins up to 6.9\,m. Direction and distance are scored jointly.

\paragraph{Computational cost.}
WHEN operates at every query (600 per minute) without RGB input. The trees (300 trees) and GRU (55k parameters) require 1.1\,ms and 0.4\,ms per query, respectively, on a single CPU thread, corresponding to approximately 0.9\,s of CPU time per minute of recording. The WHERE scorers (77k parameters) require 1.0\,ms on CPU, while the frozen V-JEPA~2-L encoder (326M parameters) dominates computational cost at 39.7\,ms per clip on an RTX~4090 in bf16.

Continuous video encoding at the WHEN query rate would require approximately 24\,s of GPU time per minute of recording. Querying WHERE only at WHEN alarms reduces encoding to 11.5--14.8 runs per minute at five false alarms per minute (0.5--0.6\,s of GPU time; 41--52$\times$ fewer runs), and 3.5--6.2 runs per minute at one false alarm per minute (97--171$\times$ fewer runs). These timings exclude WHEN feature extraction and priority-map computation.

\section{Baselines}
\label{supp:baselines}

\paragraph{CSTS~\cite{lai2024listen}.}
We evaluate the five-fold AEA checkpoints at our query times. WHEN is obtained from the heatmap probability mass at least $30^\circ$ from the current gaze within 1\,s, and WHERE from the heatmap peak at least $30^\circ$ away. As an image-based forecaster, CSTS cannot predict landings outside the camera view.

\paragraph{Ryan~\etal~\cite{ryan2026forecasting}.}
We replicate the 3D scanpath forecaster and derive WHEN and WHERE from its predicted fixations. For retraining, we retain the original inputs (last ten fixations, head poses, and frozen DINOv2 features) and encoder--decoder architecture, adding a WHEN head and training WHERE with either the original squared-error loss or our distribution loss over the cells.

\paragraph{EgoSpanLift~\cite{yun2026gaze}.}
We train following the authors' recipe on AEA and evaluate the resulting model unchanged on ADT and HD-EPIC. For retraining, we fine-tune on each split's training queries using the same number of optimisation steps across datasets ($\approx$14k), with V-JEPA~2 tokens for WHERE. WHEN is obtained from the probability mass at least $30^\circ$ from the current gaze. For WHERE, we report the better prediction of the unrestricted peak and the peak constrained to at least $30^\circ$ from the current gaze.

\section{Further Results}
\label{supp:metrics}

Tab. 7 extends Tab. 1 with 95\% confidence intervals and further WHERE metrics (within 15°, best of three, and in-view / out-of-view error); baseline training and readout details are given in Sec. 11.

\paragraph{Dense WHEN labels.}
\label{supp:dense}
\begin{table}[t]
  \centering\small
  \setlength{\tabcolsep}{4pt}
  \caption{\textbf{Dense labels.} Positives restricted by time to the shift, against all negatives.}
  \label{tab:dense}
  \vspace{2pt}
  \begin{tabular}{l ccc}
    \toprule
    WHEN AUROC & AEA & ADT & HD-EPIC \\
    \midrule
    Positive queries per shift & 8.7 & 8.9 & 9.3 \\
    All queries & .774 & .701 & .798 \\
    Positives 0--0.3\,s before the shift & .830 & .771 & .874 \\
    Positives 0.3--0.6\,s before & .761 & .682 & .770 \\
    Positives 0.6--1.0\,s before & .730 & .636 & .727 \\
    One query per shift (0.5\,s before) & .755 & .680 & .767 \\
    \bottomrule
  \end{tabular}
\end{table}

Each shift yields approximately nine positive queries. Tab.~\ref{tab:dense} evaluates WHEN across different lead times. Queries within 0.3\,s of shift onset are easiest to classify, potentially reflecting emerging head movement, but predictions remain well above chance at lead times of 0.6--1\,s. Retaining only one positive query per shift reduces AUROC by approximately 0.03 or less, suggesting that performance is not primarily driven by densely sampled positives.

\paragraph{Shift types in HD-EPIC.}
\label{supp:types}

\begin{table}[h]
\centering
\small
\setlength{\tabcolsep}{4pt}
\caption{\textbf{Performance by shift type on HD-EPIC.} Interaction shifts land within 0.3\,m of an object picked up within 3\,s. Alarm rate is evaluated at approximately five false alarms per minute. WHERE rows: the 86\% of shifts matched to a WHERE question 0.3\,s before onset.}
\label{tab:types}
\begin{tabularx}{\columnwidth}{@{}>{\raggedright\arraybackslash}X ccc@{}}
\toprule
\textbf{HD-EPIC shifts} & \textbf{Interaction} & \textbf{Task change} & \textbf{Other} \\
\midrule
Share (\%) & 26 & 56 & 18 \\
Alarm within 1\,s (\%) & 60 & 62 & 58 \\
WHERE motion ($^\circ$) $\downarrow$ & 23.7 & 25.9 & 26.2 \\
WHERE ours ($^\circ$) $\downarrow$ & \textbf{17.6} & \textbf{21.4} & \textbf{20.1} \\
Within $30^\circ$ (\%) $\uparrow$ & 67 & 61 & 62 \\
\bottomrule
\end{tabularx}
\end{table}

Tab.~\ref{tab:types} evaluates forecasting across shift types. Interaction-related shifts are anticipated at rates comparable to other shifts (alarm within 1\,s: 60\% vs.\ 58--62\%), but their landing directions are predicted more accurately ($17.6^\circ$ vs.\ $20.1$--$21.4^\circ$).

\paragraph{Next object picked up.}
\label{supp:pickup}

\begin{table}[h]
  \centering\small
  \setlength{\tabcolsep}{2pt}
  \caption{\textbf{Forecasting the next object} (HD-EPIC, unseen kitchens): share of moments whose object picked up is ranked first (top-1) or among the first three (top-3). At each WHERE question (0.3\,s before a shift) with a pick-up in the next 2\,s, the candidate objects are ranked by each forecaster's predicted density at their direction. Each forecast is used alone, without the ranker of Fig.~\ref{fig:supp-pickup}, and only on the hard moments: the object picked up is not yet looked at (neither fixated nor within $10^\circ$ of the gaze), or lies 30--60$^\circ$ from the gaze. Eye / Video: the forecaster uses eye tracking / camera frames. EgoSpanLift fine-tuned with its original inputs, and + video with V-JEPA~2 tokens (the retrained model of Tab.~\ref{tab:main}); Ryan~\etal\ retrained with our distribution loss; LookAhead with head motion only, eye and head motion, and in full (+ memory + V-JEPA~2). Oracle: ranked by the angle to the shift's true landing.}
  \begin{tabular}{l cc cc cc}
    \toprule
    & & & \multicolumn{2}{c}{Not looked at} & \multicolumn{2}{c}{30--60$^\circ$} \\
    \cmidrule(lr){4-5}\cmidrule(lr){6-7}
    Next object & Eye & Video & Top-1 & Top-3 & Top-1 & Top-3 \\
    \midrule
    Nearest to the gaze & \checkmark & -- & 3\% & 9\% & 2\% & 9\% \\
    EgoSpanLift & \checkmark & -- & 9\% & 21\% & 13\% & 28\% \\
    EgoSpanLift + video & \checkmark & \checkmark & 11\% & 24\% & 15\% & 30\% \\
    Ryan~\etal, retrained & \checkmark & \checkmark & 10\% & 21\% & 15\% & 30\% \\
    LookAhead, head only & -- & -- & 10\% & 20\% & 15\% & 31\% \\
    LookAhead, eye + head & \checkmark & -- & 11\% & 24\% & 19\% & 38\% \\
    \textbf{LookAhead, full} & \checkmark & \checkmark & \textbf{13\%} & \textbf{28\%} & \textbf{21\%} & \textbf{41\%} \\
    \midrule
    \emph{True landing (oracle)} & & & \emph{26\%} & \emph{47\%} & \emph{35\%} & \emph{59\%} \\
    \bottomrule
  \end{tabular}
  
  \label{tab:pickup-forecast}
\end{table}

We evaluate whether landing forecasts can anticipate the next object interaction before the wearer looks at the object. On held-out HD-EPIC kitchens, candidate objects are ranked by each forecaster's predicted directional density at WHERE queries followed by a pick-up within 2\,s, without further training (Tab.~\ref{tab:pickup-forecast}). When the object has not yet been looked at or lies $30$--$60^\circ$ from the current gaze, ranking by gaze proximity achieves only 2--3\% top-1 accuracy. LookAhead achieves 13\% and 21\% top-1 accuracy (28\% and 41\% top-3), compared with at most 11\% and 15\% for the baselines. Performance improves with eye tracking, and further with attention memory and video. Ranking by the true landing direction achieves 26\% and 35\% top-1 accuracy, indicating further potential for object anticipation through improved landing forecasts. Fig.~\ref{fig:supp-pickup} illustrates predictions from a ranker with and without the WHERE forecast, including successful anticipation of objects not yet looked at and failure cases.

\paragraph{Landing distance.}
\label{supp:distance}

\begin{table}[t]
  \centering\small
  \setlength{\tabcolsep}{2.5pt}
  \caption{\textbf{Landing distance.} Baselines: the median distance of the training questions, and the previous fixation's distance. Top: distance read at the predicted direction. Bottom: the distance head at the true direction (distance error alone), and the true distance placed along the predicted direction (direction error alone). $\times$: median error factor $\exp|\log(\hat d/d)|$ (1.25 = 25\% off); $<$25\%: share of shifts within 25\% of the true distance; 3D: median distance (m) between the predicted and true landing points.}
  \label{tab:distance}
  \vspace{2pt}
  \resizebox{\columnwidth}{!}{%
  \begin{tabular}{l ccc ccc ccc}
    \toprule
    & \multicolumn{3}{c}{AEA} & \multicolumn{3}{c}{ADT} & \multicolumn{3}{c}{HD-EPIC} \\
    \cmidrule(lr){2-4}\cmidrule(lr){5-7}\cmidrule(lr){8-10}
    & $\times$ & $<$25\% & 3D & $\times$ & $<$25\% & 3D & $\times$ & $<$25\% & 3D \\
    \midrule
    Train.\ median & 1.75 & 19\% & 1.02 & 1.59 & 24\% & 1.18 & 1.33 & 40\% & 0.47 \\
    Prev.\ fixation & 1.47 & 34\% & 0.98 & 1.54 & 30\% & 1.24 & 1.31 & 44\% & 0.48 \\
    Ours & 1.41 & 35\% & 0.91 & 1.46 & 32\% & 1.13 & 1.21 & 56\% & 0.43 \\
    \midrule
    Ours, true dir. & 1.30 & 43\% & -- & 1.34 & 40\% & -- & 1.13 & 75\% & -- \\
    True distance & -- & -- & 0.60 & -- & -- & 0.68 & -- & -- & 0.36 \\
    \bottomrule
  \end{tabular}}
\end{table}

The optional distance head (Sec.~\ref{supp:training}) jointly predicts landing direction and distance, changing median directional error by at most $0.5^\circ$ (Tab.~\ref{tab:abl-where}). Distance is measured from the eye at the query to the landing fixation's 3D point. At the predicted direction, median multiplicative distance errors are 1.41/1.46/1.21 on AEA/ADT/HD-EPIC, compared with 1.47/1.54/1.31 using the previous fixation's distance and 1.75/1.59/1.33 using the training-set median (Tab.~\ref{tab:distance}). At the true direction, 43\%/40\%/75\% of predictions are within 25\% of the true distance.

\begin{figure*}[t]
    \centering
    \includegraphics[width=\textwidth]{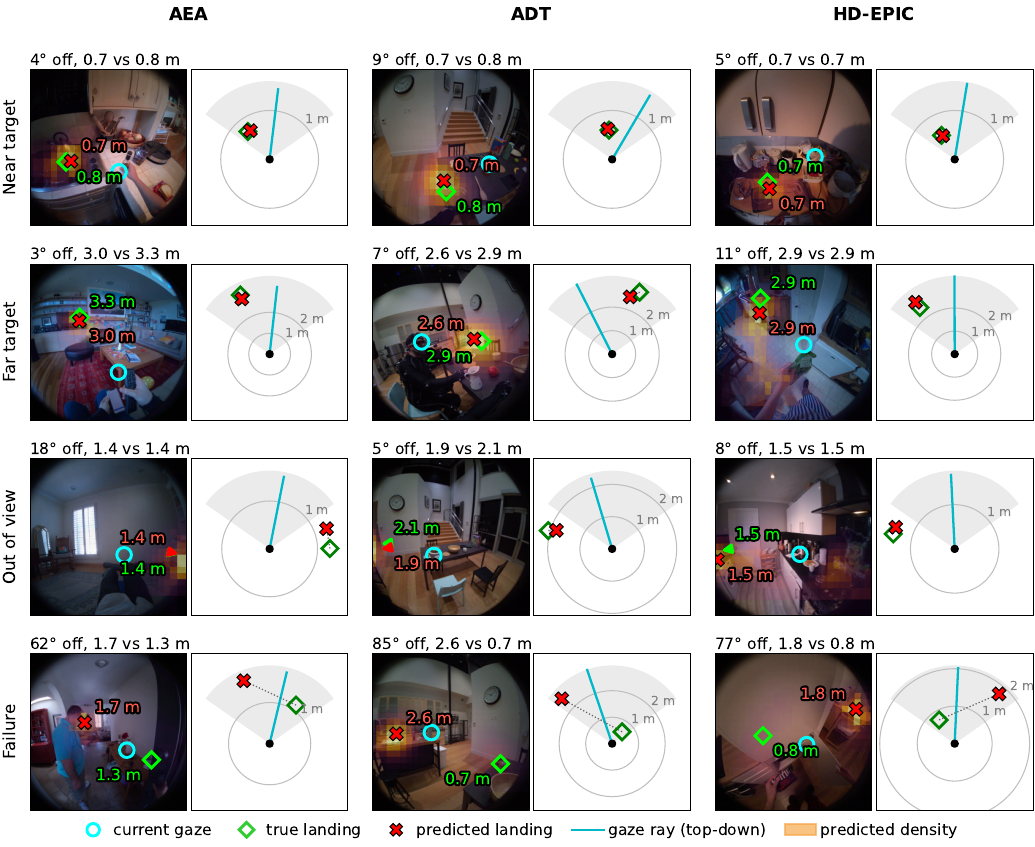}
    \caption{\textbf{Direction and distance of the next landing,} predicted 0.3\,s before shift onset. Columns correspond to datasets; rows show successful near (${<}1$\,m) and far (${>}2.5$\,m) predictions (direction within $12^\circ$, distance within 25\%), out-of-view landings (within $20^\circ$ and 25\%), and failures (direction error greater than $45^\circ$). Each example shows the query frame with predicted directional density, current gaze, and true and predicted landings and distances (arrows indicate out-of-view directions), alongside a top-down view of the head frame (forward up; grey: camera field of view; rings at 1, 2 and 4\,m). Dotted lines indicate 3D landing error. Titles report directional error and predicted versus true distance. Examples are randomly sampled from queries satisfying each criterion; aggregate results are reported in Tab.~\ref{tab:distance}.}
    \label{fig:supp-distance}
\end{figure*}

Median 3D landing errors are 0.91/1.13/0.43\,m. Substantial error remains when the true distance is placed along the predicted direction (0.60/0.68/0.36\,m), indicating that directional accuracy remains an important limiting factor. Fig.~\ref{fig:supp-distance} illustrates near, far, and out-of-view landings alongside failure cases, where large directional errors contribute to inaccurate 3D predictions.

\subsection{Understanding the Gaze-Centred Geometry Gain}
\label{supp:geo-gain}
Gaze-centred geometry provides the largest improvement on the two smaller datasets. With grid size fixed at 960 cells, it reduces median landing error by $2.7^\circ$ on AEA and $2.2^\circ$ on ADT, but only $0.2^\circ$ on HD-EPIC (Tab.~\ref{tab:abl-where}). Comparing the full head-frame (HF, 468 cells) and gaze-centred (GC, 960 cells) configurations reveals a similar pattern, with gains of $3.3^\circ$, $2.5^\circ$, and $0.5^\circ$, respectively.

Median shift magnitudes are comparable across datasets ($42.1$--$42.9^\circ$). Moreover, the same pattern emerges with motion alone, with gains of $2.0^\circ$, $2.3^\circ$, and $0.2^\circ$, indicating that it is not attributable to attention memory alone.

\paragraph{Effect of training size.}
\label{supp:dose}

\begin{table}[!htbp]
\centering
\small
\setlength{\tabcolsep}{4pt}
\caption{\textbf{Effect of training size.} WHERE median landing error ($^\circ$) of the full model, trained on 10--100\% of each fold's training recordings; test sets unchanged. Training shifts: mean per fold. Gain: head-frame $-$ gaze-centred. x: not run.}
\begin{tabularx}{\columnwidth}{@{}>{\raggedright\arraybackslash}X cccc@{}}
\toprule
\textbf{Median error ($^\circ$) $\downarrow$} & \textbf{10\%} & \textbf{25\%} & \textbf{50\%} & \textbf{100\%} \\
\midrule
\multicolumn{5}{@{}l}{\emph{AEA}} \\
\quad \emph{training shifts} & \emph{0.4k} & \emph{1.0k} & \emph{2.0k} & \emph{4.2k} \\
Head-frame, 468 cells & x & 34.4 & 31.7 & 29.4 \\
Gaze-centred, 960 cells & x & \textbf{32.9} & \textbf{29.6} & \textbf{26.1} \\
\quad \emph{gain} & x & \emph{1.5} & \emph{2.1} & \emph{3.3} \\
\addlinespace
\multicolumn{5}{@{}l}{\emph{ADT}} \\
\quad \emph{training shifts} & \emph{0.4k} & \emph{1.0k} & \emph{2.0k} & \emph{4.0k} \\
Head-frame, 468 cells & x & 30.1 & 27.7 & 25.7 \\
Gaze-centred, 960 cells & x & \textbf{28.7} & \textbf{26.0} & \textbf{23.2} \\
\quad \emph{gain} & x & \emph{1.4} & \emph{1.7} & \emph{2.5} \\
\addlinespace
\multicolumn{5}{@{}l}{\emph{HD-EPIC}} \\
\quad \emph{training shifts} & \emph{2.2k} & \emph{5.7k} & \emph{11.3k} & \emph{22.5k} \\
Head-frame, 468 cells & 26.1 & 22.4 & 21.3 & 21.0 \\
Gaze-centred, 960 cells & \textbf{24.1} & \textbf{21.6} & \textbf{20.9} & \textbf{20.5} \\
\quad \emph{gain} & \emph{2.0} & \emph{0.8} & \emph{0.4} & \emph{0.5} \\
\bottomrule
\end{tabularx}

\label{tab:dose}
\end{table}
Training-data availability partly explains this pattern (Tab.~\ref{tab:dose}). AEA and ADT provide approximately 4k training shifts per fold, compared with 22.5k for HD-EPIC. We train the full HF and GC configurations on identical subsets of recordings at each training size. On AEA, the GC gain increases from $1.5^\circ$ to $2.1^\circ$ and $3.3^\circ$ as the training share increases from 25\% to 50\% and 100\%; on ADT, it increases from $1.4^\circ$ to $1.7^\circ$ and $2.5^\circ$. Conversely, on HD-EPIC, the gain decreases from $2.0^\circ$ at 10\% to $0.8^\circ$ at 25\%, remaining at $0.4$--$0.5^\circ$ with 50--100\% of the data. The paired 95\% CIs at 10, 25, 50 and 100\% are $[1.6, 2.3]$, $[0.6, 1.1]$, $[0.2, 0.6]$, and $[0.2, 0.6]$, respectively.

These trends suggest that GC provides an inductive bias that enables the model to learn shift structure from fewer examples. Its advantage initially increases as sufficient training data become available, but decreases once HF learns comparable structure.

Training size alone, however, does not fully explain the cross-dataset differences. With 25\% of HD-EPIC (5.7k shifts), the GC gain is only $0.8^\circ$, compared with $3.3^\circ$ on AEA with 4.2k shifts. This suggests that shift structure in HD-EPIC may also be easier to learn in the head frame.

\paragraph{What does gaze-centred geometry learn more efficiently?}
\begin{table*}[t]
  \centering\small
  \setlength{\tabcolsep}{4.6pt}
  \caption{\textbf{Jump length and direction} of the predicted landing, head-frame (HF) vs.\ gaze-centred (GC), full model. Gain: reduction in median landing error. Probability ${<}30^\circ$: predicted probability assigned to jumps shorter than $30^\circ$. Jump-length / direction error: median error of the predicted landing as a jump from the current gaze. Gap recovered: share of the gain obtained by giving the HF prediction the GC jump length or the GC direction. x: gain of at most $0.5^\circ$, not computed.
  }
  \begin{tabular}{l c cc cc cc cc}
    \toprule
    & & \multicolumn{2}{c}{Probability ${<}30^\circ$ (\%)} & \multicolumn{2}{c}{Jump-length error ($^\circ$)} & \multicolumn{2}{c}{Jump-direction error ($^\circ$)} & \multicolumn{2}{c}{Gap recovered by GC} \\
    \cmidrule(lr){3-4}\cmidrule(lr){5-6}\cmidrule(lr){7-8}\cmidrule(lr){9-10}
    Training data (shifts) & Gain ($^\circ$) & HF & GC & HF & GC & HF & GC & length & direction \\
    \midrule
    AEA 25\% (1.0k)       & 1.5 & 25 & 24 & 13.5 & 13.4 & 38.9 & \textbf{33.9} & $-$37\% & \textbf{76\%} \\
    AEA 50\% (2.0k)       & 2.1 & 25 & 22 & 12.9 & 11.9 & 33.1 & \textbf{29.7} & 3\% & \textbf{44\%} \\
    AEA 100\% (4.2k)      & 3.3 & 23 & 17 & 11.8 & \textbf{8.9} & 28.8 & 26.2 & \textbf{61\%} & 20\% \\
    ADT 100\% (4.0k)      & 2.5 & 22 & 16 & 11.4 & \textbf{8.5} & 24.1 & 23.7 & \textbf{84\%} & $-$2\% \\
    HD-EPIC 10\% (2.2k)   & 2.0 & 24 & 20 & 12.5 & \textbf{11.0} & 23.0 & 21.9 & \textbf{55\%} & 7\% \\
    HD-EPIC 25\% (5.7k)   & 0.8 & 18 & 16 & 9.7 & \textbf{8.6} & 20.6 & 20.1 & \textbf{50\%} & 6\% \\
    HD-EPIC 50\% (11.3k)  & 0.4 & 15 & 15 & 8.6 & 8.1 & 19.7 & 19.5 & x & x \\
    HD-EPIC 100\% (22.5k) & 0.5 & 14 & 14 & 8.2 & 7.9 & 19.4 & 18.9 & x & x \\
    \bottomrule
  \end{tabular}
  
  \label{tab:supp-jump}
\end{table*}

To understand the source of the GC advantage, we decompose each landing into jump length and direction relative to the current gaze (Tab.~\ref{tab:supp-jump}). On ADT, GC reduces median jump-length error from $11.4^\circ$ to $8.5^\circ$, while jump-direction errors remain comparable.

Replacing the HF-predicted jump length with the GC prediction, while retaining the HF direction, recovers 50--84\% of the GC gain on full-data AEA and ADT and on HD-EPIC with 10--25\% of its training data. Replacing only the direction recovers at most 20\% in these settings. The exception is AEA with 25--50\% of its training data, where improvements arise primarily from jump direction.

\begin{figure*}[t]
  \centering
  \includegraphics[width=\textwidth]{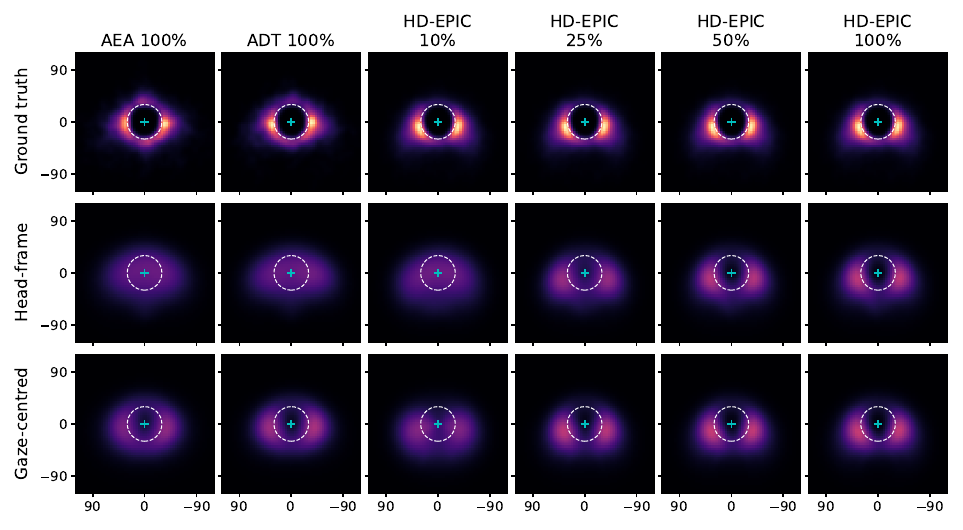}
 \caption{\textbf{Where the next look lands, relative to the current gaze} ($+$ at the centre; horizontal and vertical shift in degrees, positive horizontal to the wearer's left; dashed circle: $30^\circ$, the minimum shift). Rows: true landings, and the predictions of the motion-only model with head-frame or gaze-centred geometry. Columns: AEA and ADT with all training data, HD-EPIC with 10--100\%. One colour scale for all panels (brighter: more probability); the full model's share of probability within $30^\circ$ of the gaze is in Tab.~\ref{tab:supp-jump}.}

  \label{fig:supp-jump-maps}
\end{figure*}

The predicted distributions provide complementary evidence (Tab.~\ref{tab:supp-jump}; Fig.~\ref{fig:supp-jump-maps} for the motion-only model). In these settings, HF assigns 18--24\% of its probability to jumps shorter than $30^\circ$. Removing this probability mass from both models retains 68--83\% of the GC gain, suggesting that GC improves jump-length estimation beyond suppressing short displacements. Although both models receive angular distance from the current gaze, GC explicitly represents candidate directions as gaze-relative displacements, facilitating the learning of shift structure.

\paragraph{Explaining the cross-dataset pattern.}
GC achieves a median jump-length error of $8.9^\circ$ with 4.2k AEA training shifts, whereas HF achieves comparable errors ($8.2$--$8.6^\circ$) with 11.3k--22.5k HD-EPIC shifts (Tab.~\ref{tab:supp-jump}). The GC advantage is largest when it substantially improves jump-length estimation (full-data AEA and ADT, and 10\% of HD-EPIC), and diminishes as both models achieve comparable accuracy. Together, these results suggest that gaze-centred geometry improves the learning efficiency of gaze-relative shift structure, particularly jump magnitude, with greater benefits in limited-data regimes.

\end{document}